\documentclass[11pt,a4paper]{article}
\usepackage[margin=25mm]{geometry}
\usepackage[T1]{fontenc}
\usepackage[utf8]{inputenc}
\usepackage{lmodern,microtype}
\usepackage{amsmath,amssymb,amsthm,mathtools}
\usepackage{graphicx,booktabs,tabularx,array}
\usepackage[font=small,labelfont=bf]{caption}
\usepackage{subcaption,float}
\usepackage[numbers,sort&compress]{natbib}
\usepackage{xcolor,tikz}
\usetikzlibrary{arrows.meta,positioning,calc}
\usepackage{enumitem}
\usepackage{listings}
\usepackage[section]{placeins}
\usepackage{seqsplit}
\usepackage[colorlinks=true,linkcolor=black,citecolor=black,urlcolor=blue!45!black,breaklinks=true]{hyperref}
\hypersetup{pdftitle={ThermoShift: Cooling Prediction and One-Step Policy Evaluation under Distribution Shift},pdfauthor={Soumyadip Sarkar},pdfkeywords={synthetic time series, building control, counterfactual evaluation}}
\newtheorem{proposition}{Proposition}
\newtheorem{theorem}{Theorem}
\newtheorem{assumption}{Assumption}
\newcommand{\E}{\mathbb{E}}

\newcommand{\ind}{\mathbf{1}}
\newcommand{\degreeC}{\ensuremath{^\circ\mathrm{C}}}
\newcommand{\clip}{\operatorname{clip}}
\newcommand{\code}[1]{\texttt{\detokenize{#1}}}

\setlist{itemsep=2pt,topsep=4pt}
\newcommand{\TenMSeconds}{16.46}
\newcommand{\TenMGB}{2.000}

\newcommand{\RidgeTestMAE}{0.280}
\newcommand{\PersistenceTestMAE}{0.705}
\newcommand{\RidgeSensorMAE}{1.985}
\newcommand{\PersistenceSensorMAE}{2.465}
\newcommand{\SensorMinimumTemp}{-3.51}
\newcommand{\GBTestMAE}{0.271}
\newcommand{\GBSensorMAE}{1.766}
\newcommand{\GBHeatMAE}{0.619}
\newcommand{\RidgeHeatMAE}{0.355}
\newcommand{\OneWorkerSeconds}{25.11}
\newcommand{\FourWorkerSeconds}{8.74}
\newcommand{\EightWorkerSeconds}{6.16}
\newcommand{\FourWorkerSpeedup}{2.87}
\newcommand{\EightWorkerSpeedup}{4.08}
\newcommand{\GBSensorRatio}{6.51}
\newcommand{\IPSTestAbsError}{0.0021}
\newcommand{\SNIPSTestAbsError}{0.0019}
\newcommand{\IPSHeatAbsError}{0.0280}
\newcommand{\SNIPSHeatAbsError}{0.0257}
\newcommand{\IPSSensorAbsError}{0.0122}
\newcommand{\SNIPSSensorAbsError}{0.0081}

\title{ThermoShift: Cooling Prediction and One-Step Policy Evaluation under Distribution Shift}
\author{Soumyadip Sarkar}
\date{}
\begin{document}
\maketitle
\begin{abstract}
\footnotetext{The code is available at: \url{https://github.com/neuralsorcerer/thermoshift}}
Building-control logs couple imperfect observations to actions that alter subsequent temperatures. This dependence complicates both prediction under changing conditions and evaluation of alternative actions. We present ThermoShift, a synthetic benchmark that combines hourly single-zone cooling trajectories with recorded action probabilities and matched one-step outcomes for three cooling levels. A resistance--capacitance model supplies an exact constant-forcing transition, while separate weather and sensor scenarios create distribution shifts across disjoint building groups. The matched outcomes define an oracle for policy evaluation at states visited by the logger. We derive thermal contraction and action-ordering properties, finite-horizon fault rates, and the conditions for importance-weighted estimation of this target. Experiments use 30 datasets of one million decisions each spanning five seeds, three exploration levels, and two logging modes. Gradient boosting achieves ordinary-test temperature MAE of \GBTestMAE\degreeC, increasing to \GBSensorMAE\degreeC\ under sensor shift. Ridge has lower heatwave MAE than gradient boosting, \RidgeHeatMAE\degreeC\ versus \GBHeatMAE\degreeC. At the default exploration level, mean absolute IPS errors are \IPSTestAbsError, \IPSHeatAbsError, and \IPSSensorAbsError\ reward units on the ordinary, heatwave, and sensor tests, respectively. Eighteen timing trials include ten-million-decision generation with a median of \TenMSeconds\ seconds and \TenMGB\ GB of output in the measured environment. These results establish a reproducible setting for examining prediction robustness and one-step evaluation with known simulator outcomes.
\end{abstract}
\section{Introduction}
Cooling control links a prediction problem to a decision problem. A controller observes indoor conditions, chooses a cooling input, and changes the temperature that will be observed next. Outdoor weather, occupancy, and thermal inertia shape that response, while sensor noise and missing readings limit the information available when the action is chosen. A model trained on ordinary operating logs must therefore cope with both imperfect observations and changes in the conditions under which those logs were collected.

Prediction accuracy alone leaves an important question unanswered: what would have happened if a different action had been taken? Operational logs contain the outcome of the chosen action, but usually omit the outcomes of its alternatives. Comparing an estimator with a known counterfactual target is consequently difficult. The distinction becomes sharper over time because an alternative controller also changes the future states it visits. A benchmark should identify which of these questions its data can answer and provide the information needed to evaluate that question directly.

ThermoShift addresses the one-step problem through an explicit synthetic cooling model. Each building contributes a trajectory of hourly decisions. At every decision, the simulator computes the outcomes of off, half, and full cooling from the same current state and exogenous inputs. It stores these branches in an oracle view and stores the context, sampled action, sampling probabilities, and factual outcomes in a logged view. The sampled branch advances the trajectory. This construction permits direct comparison between a policy-value estimate and the target policy's one-step reward averaged over the logger's states.

The benchmark combines this paired representation with building-level distribution shifts and indexed data generation. A heatwave scenario changes outdoor temperature, cooling efficiency, and outage dynamics; a sensor scenario changes drift and dropout. Entire buildings are assigned to training, validation, or testing, so evaluation concerns held-out trajectories. Indexed pseudorandom inputs allow generation to be divided across batches and workers while retaining each building's scientific configuration.

This paper develops the model, its analytical properties, and an empirical study of the resulting tasks. The main contribution is an integrated experimental construction: controlled trajectory generation, matched action outcomes, explicit information boundaries, and reproducible evaluation. The thermal and importance-weighting results establish the behavior and interpretation of that construction. Across five seeds, the experiments examine how weather and sensor shifts affect fixed prediction baselines, how exploration and logger information affect one-step policy estimation, and how generation scales to ten million decisions. The results show that the best ordinary-domain predictor need not have the lowest shifted-domain error, while the supplied propensities and oracle outcomes make policy-estimation error directly measurable.

\section{Related work}
Low-order resistance--capacitance (RC) models represent building heat dynamics using a small number of thermal states. Bacher and Madsen study how suitable model structures can be identified from building measurements~\cite{bacher2011}. ThermoShift adopts a one-state RC structure with sampled parameters. Its role is to define a transparent experimental population in which the hourly transition and action effects can be derived explicitly.

Building-control environments provide several complementary settings for evaluating controllers. BOPTEST combines building emulators with an interface and common performance indicators~\cite{boptest2021}. CityLearn v2 supports building and community energy management~\cite{citylearn2024}, and Sinergym connects reinforcement-learning workflows to EnergyPlus simulations~\cite{sinergym2025}. The Smart Buildings Control Suite combines building telemetry with simulation for HVAC-policy development~\cite{smartbuildings2024}. These environments emphasize interaction with building models and control performance. ThermoShift emphasizes exported trajectories whose logged decisions can be joined to all three one-step outcome branches.

Counterfactual modeling also plays a direct role in learning controllers. Counter-Dyna uses counterfactual surrogate models to augment Dyna-style reinforcement learning for HVAC control~\cite{counterdyna2026}. ThermoForce separates a passive forecasting component from a physics-structured response to control interventions~\cite{thermoforce2026}. A related smart-building stress-testing framework separates latent physical state from sensor corruption and compares sensor-driven policies with an oracle controller~\cite{sensorstress2026}. ThermoShift focuses on a different evaluation unit: a candidate action applied to each state in a logged trajectory, with its matched simulator outcome retained for scoring. This makes the policy-evaluation target explicit without requiring a learned counterfactual model.

Importance weighting provides the statistical basis for reusing outcomes collected under a different action-selection mechanism. Horvitz--Thompson estimation supplies a classical foundation~\cite{horvitz1952}, and self-normalization yields a ratio estimator used in counterfactual learning~\cite{swaminathan2015}. Doubly robust approaches combine outcome and propensity information in contextual evaluation~\cite{dudik2011}; sequential extensions also account for action-dependent state visitation~\cite{jiang2016}. We use inverse propensity scoring (IPS) and self-normalized IPS (SNIPS) as fixed baselines with supplied propensities. Building-level uncertainty follows cluster-based inference, allowing dependence among hours within a trajectory~\cite{cameron2015}.

\section{Data-generating process}\label{sec:model}
\subsection{Decisions, trajectories, and split membership}
Let $N$ be the requested number of decisions and $H\geq2$ the nominal trajectory length. There are
\begin{equation}
 B=\left\lceil\frac{N}{H}\right\rceil,\qquad
 L_b=\min(H,N-bH),\qquad b=0,\ldots,B-1
 \label{eq:lengths}
\end{equation}
buildings and stored lengths. Stored steps satisfy $0\leq t<L_b$ and have identifier $i=bH+t$. The default $H=168$ represents one synthetic week; each step lasts one hour. Each building belongs to exactly one of five splits. A hash of its identifier and the seed assigns a bucket in $\{0,\ldots,99\}$, divided into groups of sizes $70,10,10,5,5$. These determine train, validation, test, heatwave, and sensor splits. The realized split proportions depend on the identifiers and seed. Entire trajectories remain together.

\subsection{Building parameters and exogenous inputs}
Write $U_j$ for a building-indexed uniform draw and $Z_j$ for a building-indexed normal draw under the idealized stochastic description. Section~\ref{sec:repro} describes their indexed implementation. Table~\ref{tab:parameters} gives the thermal and equipment parameters. Each is constant within a trajectory. The setpoint is $T_b^\star=23+2U_8$, and the initial true temperature is $T_{b,0}=T_b^\star+Z_{14}$. Area-scaled conductance and capacity induce a range of response times without requiring a separate parameter fit.

\begin{table}[htbp]
\centering\small
\caption{Building-level parameterization. $A$ is floor area; $P$ is rated electrical cooling input. Draw subscripts identify streams in the source.}\label{tab:parameters}
\begin{tabular}{lll}
\toprule
Quantity & Generation rule & Unit \\
\midrule
Area $A$ & $50+250U_1$ & m$^2$ \\
Conductance $G$ & $0.0025A(0.65+0.70U_3)$ & kW/$^\circ$C \\
Thermal capacity $C$ & $0.040A(0.7+0.60U_4)$ & kWh/$^\circ$C \\
Electrical capacity $P$ & $0.025A(0.8+0.4U_5)$ & kW \\
Solar aperture $A_s$ & $A(0.035+0.065U_6)$ & m$^2$ \\
Nominal COP $\eta_0$ & $3.2+0.8U_7$ & dimensionless \\
Population $n$ & $1+\lfloor AU_9/35\rfloor$ & people \\
\bottomrule
\end{tabular}
\end{table}

Outdoor temperature combines a diurnal cycle, a building offset, and a serially correlated disturbance. With hour $h_t=t\bmod24$,
\begin{align}
 w_{b,-1}&=0,& w_{b,t}&=0.92w_{b,t-1}+0.35Z_{101,t},\\
 T^{\mathrm{out}}_{b,t}&=29+5\sin\!\left(\frac{2\pi(h_t-9)}{24}\right)+2Z_{11}+8I_b^{\mathrm{hot}}+w_{b,t}.
 \label{eq:weather}
\end{align}
Here $I_b^{\mathrm{hot}}$ identifies the heatwave split. Hourly occupancy, irradiance, tariff, carbon intensity, and grid availability enter the transition and reward. Their complete rules appear in Appendix~\ref{app:forcing}. Each forcing term is held constant during the next hourly transition. Occupancy is an idealized observed count, and the tariff and carbon intensity are generated signals.

Let $g_{b,t}\in\{0,1\}$ indicate grid availability, $o_{b,t}$ occupancy, $\ell_{b,t}$ requested background electrical load, and $I_{b,t}$ irradiance. Total non-cooling heat is
\begin{equation}
 Q_{b,t}=0.12o_{b,t}+g_{b,t}\ell_{b,t}
       +\frac{I_{b,t}A_{s,b}}{1000}+0.06Z_{110,t}.
 \label{eq:heat}
\end{equation}
The last disturbance is shared across all potential actions for the same decision. Cooling efficiency is
\begin{equation}
 \eta_{b,t}=\clip\!\left(\eta_{0,b}-0.045\max(T^{\mathrm{out}}_{b,t}-25,0),1.2,5\right)
 (1-0.15I_b^{\mathrm{hot}}).
 \label{eq:cop}
\end{equation}
Applying the heatwave multiplier after clipping gives a minimum efficiency of $1.02$ in the heatwave domain and $1.2$ elsewhere. Thus the heatwave split combines hotter weather, degraded cooling efficiency, and a higher outage-entry rate.

\subsection{Thermal transition and outcome branches}
Action index $k\in\{0,1,2\}$ selects electrical level $a_k=k/2$. For one building-hour, suppress the subscripts and consider the within-hour dynamics at time $s\in[0,\Delta]$:
\begin{equation}
 C\frac{dT(s)}{ds}=G\big(T^{\mathrm{out}}-T(s)\big)+Q-\eta P a_k g,
 \qquad \Delta=1\ \mathrm{h}.
 \label{eq:ode}
\end{equation}
Defining $\alpha=1-\exp(-G\Delta/C)$, the potential next temperature is
\begin{equation}
 T^+(k)=T+\alpha\left(T^{\mathrm{out}}-T+\frac{Q-\eta P a_k g}{G}\right).
 \label{eq:thermal}
\end{equation}
The source computes $\alpha$ as \code{-expm1(-G/C)} to avoid the subtractive cancellation in $1-\exp(-G/C)$. All three branches are computed from the same current state and exogenous inputs. The sampled branch becomes the next state, $T_{b,t+1}=T^+_{b,t}(A_{b,t})$. Cooling remains at the selected level for the full hour, with no thermostat cutoff or hard temperature constraint.

With price $p$ and carbon intensity $c$, the one-hour outcome vector follows
\begin{align}
 E(k)&=g(\ell+Pa_k)\Delta,\qquad K(k)=pE(k),\qquad M(k)=cE(k),\\
 d(k)&=\max\big(|T^+(k)-T^\star|-1,0\big),\\
 R(k)&=-\left[K(k)+\lambda_c M(k)+\lambda_d\,u\,d(k)^2\right].
 \label{eq:reward}
\end{align}
The occupancy weight is $u=1$ when $o>0$ and $u=0.1$ otherwise.
Defaults are $\lambda_c=0.05$ currency-equivalent/kg and $\lambda_d=0.30$ currency-equivalent/$^\circ$C$^2$. Energy is kWh, $M$ is kgCO$_2$e, and $R$ is a nonpositive currency-equivalent score. Discomfort measures the endpoint deviation beyond a one-degree comfort band; the reward assigns its squared value an occupancy-dependent weight.

\subsection{Sensor process and logging policy}
A binary dropout process determines whether the current sensor reading is available. Its entry and persistence probabilities are $(0.008,0.50)$ in ordinary and heatwave splits and $(0.10,0.85)$ in the sensor split. The process starts inactive at $t=-1$ and transitions before the first stored observation. Bias and readings are
\begin{align}
 \beta_{b,t}&=0.12Z_{12}+\sigma_b Z_{13}\frac{t}{H-1},
 &\sigma_b&=\begin{cases}3,&\text{sensor split},\\0.20,&\text{otherwise},\end{cases}\\
 Y_{b,t}&=T_{b,t}+\beta_{b,t}+0.15Z_{108,t}.
 \label{eq:sensor}
\end{align}
Dropout produces an Arrow null in the current-reading field. The last available reading is retained, with $T_b^\star$ used before the first available measurement. Sensor age is zero when a reading is available and increments during dropout. Bias uses the nominal $H$ even when the final stored trajectory is shorter.

Let $q_{32}(x)$ denote conversion to the exported float32 representation. The ordinary logger uses $\widetilde T=q_{32}(Y^{\mathrm{last}})$. The optional \code{hidden_confounding} mode uses
\begin{equation}
 \widetilde T=q_{32}(Y^{\mathrm{last}})+0.8\big(T-q_{32}(Y^{\mathrm{last}})\big).
 \label{eq:latentlogger}
\end{equation}
The remaining policy inputs are also quantized to the exported representation before probability calculation. Define
\begin{align}
 D&=\clip\!\left(\frac{\widetilde T-q_{32}(T^\star)
       +0.15[q_{32}(T^{\mathrm{out}})-q_{32}(T^\star)]}{3},0,1\right),\\
 z_k&=-5(a_k-D)^2-0.7q_{32}(p)q_{32}(P)a_k,\\
 \mu_k&=(1-\epsilon)\frac{e^{z_k}}{\sum_{j=0}^2e^{z_j}}+\frac{\epsilon}{3},
 \qquad 0<\epsilon\leq1.
 \label{eq:policy}
\end{align}
A separate indexed uniform draw selects the action from the cumulative probabilities. The full probability vector and the selected-action probability are stored as float64. In latent-state logging, these probabilities incorporate the unobserved true temperature; they are still the probabilities supplied to the action sampler.

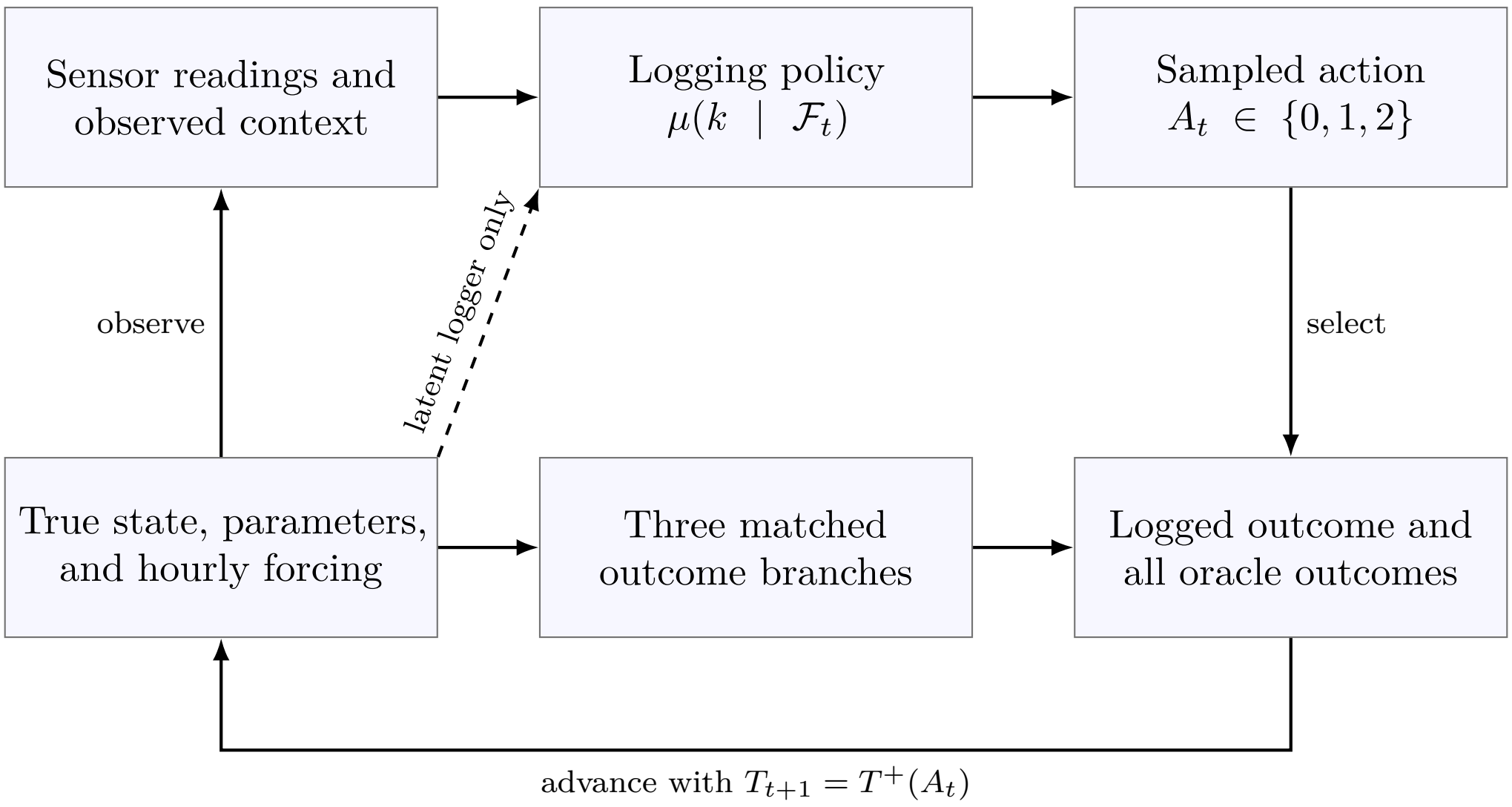
\begin{figure}[htbp]
\centering
\begin{tikzpicture}[node distance=11mm and 9mm,box/.style={draw=black!55,fill=blue!3,align=center,text width=36mm,minimum height=16mm,font=\small},arr/.style={-{Latex[length=2mm]},thick}]
\node[box] (context) {Sensor readings and\\observed context};
\node[box,right=of context] (policy) {Logging policy\\$\mu(k\mid\mathcal F_t)$};
\node[box,right=of policy] (action) {Sampled action\\$A_t\in\{0,1,2\}$};
\node[box,below=24mm of context] (state) {True state, parameters,\\and hourly forcing};
\node[box,right=of state] (branches) {Three matched\\outcome branches};
\node[box,right=of branches] (records) {Logged outcome and\\all oracle outcomes};
\draw[arr] (state) -- node[left,font=\scriptsize] {observe} (context);
\draw[arr] (context) -- (policy);
\draw[arr] (policy) -- (action);
\draw[arr] (state) -- (branches);
\draw[arr] (branches) -- (records);
\draw[arr] (action) -- node[right,font=\scriptsize] {select} (records);
\draw[arr,dashed] (state.north east) -- node[sloped,above,font=\scriptsize] {latent logger only} (policy.south west);
\coordinate (lower) at ([yshift=-10mm]records.south);
\draw[arr] (records.south) -- (lower) -- node[below,font=\scriptsize] {advance with $T_{t+1}=T^+(A_t)$} (state.south |- lower) -- (state.south);
\end{tikzpicture}
\caption{Data flow for one decision. Observed context includes building characteristics and hourly exogenous inputs. The three branches share the current true state and forcing. The sampled action selects the factual outcome and next state; all branches remain available in the oracle view. The dashed path supplies true temperature only in latent-state logging.}\label{fig:mechanism}
\end{figure}

\section{Mathematical properties}\label{sec:properties}
The model exposes three useful analytical features: a thermal response time, a signed effect of cooling, and a finite-horizon reference for fault rates. The identities below use real arithmetic; the exported data retain the corresponding relations up to the stated floating-point conversions.

\begin{proposition}[Exact transition and shared-forcing contraction]\label{prop:thermal}
For $C,G>0$ and constant within-hour forcing, Equation~\eqref{eq:thermal} solves Equation~\eqref{eq:ode}. For two initial temperatures $T$ and $\widehat T$ with identical parameters, forcing, and action,
\begin{equation}
 |T^+(k)-\widehat T^+(k)|=e^{-G\Delta/C}|T-\widehat T|.
 \label{eq:contraction}
\end{equation}
For the parameter ranges in Table~\ref{tab:parameters}, $G/C\in[1/32,27/224]$ h$^{-1}$. Thus the thermal time constant $C/G$ lies in $[224/27,32]$ hours.
\end{proposition}
\begin{proof}
Set $T_\infty=T^{\mathrm{out}}+(Q-\eta Pa_kg)/G$. Then
$\dot T=-(G/C)(T-T_\infty)$. Multiplying by $e^{Gs/C}$ and integrating gives
$T(s)=T_\infty+(T(0)-T_\infty)e^{-Gs/C}$. At $s=\Delta$, rearrangement yields Equation~\eqref{eq:thermal}. Subtracting the solutions for two initial states eliminates $T_\infty$ and proves Equation~\eqref{eq:contraction}. Finally,
\[
 \frac GC=\frac1{16}\frac{0.65+0.70U_3}{0.7+0.60U_4}
 \in\left[\frac1{16}\frac{0.65}{1.30},\frac1{16}\frac{1.35}{0.70}\right]
 =\left[\frac1{32},\frac{27}{224}\right].
\]
Taking positive reciprocals establishes the time-constant range.
\end{proof}
The contraction compares trajectories subject to the same action and forcing sequence. A feedback controller may select different actions after a state perturbation; Equation~\eqref{eq:contraction} alone does not establish a contraction for that closed-loop process.

\begin{figure}[htbp]
\centering\includegraphics[width=\linewidth]{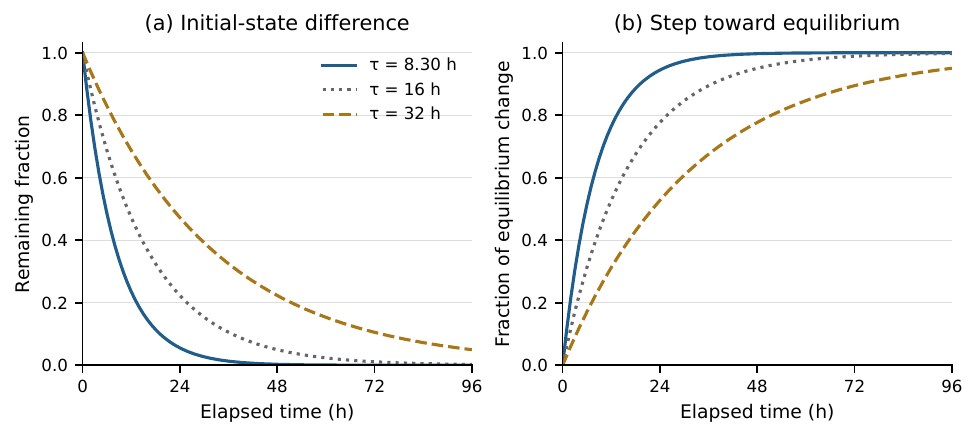}
\caption{Analytical thermal responses under constant equilibrium temperature. Panel (a) plots $e^{-s/\tau}$, the remaining fraction of an initial-state difference for identical forcing and actions. Panel (b) plots $1-e^{-s/\tau}$, the fraction of a fixed equilibrium change reached from the old equilibrium. Curves use the two bounding time constants and an interior value, $\tau=16$ h. Curves are analytical solutions of the specified RC model.}\label{fig:thermalresponse}
\end{figure}
Figure~\ref{fig:thermalresponse} shows the resulting response times. A larger time constant preserves more of an initial temperature difference and produces a slower response to a new equilibrium.

\FloatBarrier
\begin{proposition}[Ordering, outage identity, and factual consistency]\label{prop:branches}
For $k<j$, potential next temperatures and electricity satisfy
\begin{align}
 T^+(j)-T^+(k)&=-\frac{\alpha\eta Pg}{G}(a_j-a_k)\leq0,\\
 E(j)-E(k)&=gP\Delta(a_j-a_k)\geq0.
 \label{eq:ordering}
\end{align}
When $g=0$, all action branches have the same six recorded outcomes. For each stored row, each factual outcome equals the exported potential outcome indexed by its factual action.
\end{proposition}
\begin{proof}
Subtract the corresponding thermal and electrical expressions; all action-independent terms cancel. All remaining factors have the indicated signs. With $g=0$, cooling and served electricity vanish, so temperature, energy, cost, emissions, discomfort, and reward are independent of action. Factual outcomes and their matching potential outcomes are selected from the same arrays and converted to float32, preserving their equality on export.
\end{proof}
Discomfort and reward need not be monotone in cooling: additional cooling can move temperature either toward or beyond the comfort interval while increasing electricity use. The oracle action maximizes the \emph{serialized} one-step rewards; ties choose the smallest index. This definition remains unambiguous when float32 quantization turns nearby values into a tie.

\begin{proposition}[Finite-horizon binary-event rate]\label{prop:markov}
Let $X_{-1}=0$ and let a binary chain have entry probability $a$ from state zero and persistence probability $b$ from state one, with $0<a<1$ and $0\leq b<1$. Define $r=b-a$ and $q_\infty=a/(1-b+a)$. The event probability at stored step $t$ and mean event probability over $L$ steps are
\begin{equation}
 q_t=q_\infty(1-r^{t+1}),\qquad
 \overline q_L=q_\infty\left[1-\frac{r(1-r^L)}{L(1-r)}\right].
 \label{eq:markov}
\end{equation}
\end{proposition}
\begin{proof}
The law of total probability gives $q_t=a(1-q_{t-1})+bq_{t-1}=a+rq_{t-1}$. The fixed point satisfies $q_\infty=a+rq_\infty$. Subtract it, iterate from $q_{-1}=0$, and obtain the first identity. Sum $r^{t+1}$ from $t=0$ to $L-1$ using the geometric-series formula to obtain the second.
\end{proof}
These expressions apply to sensor dropout and grid outage under the stochastic interpretation of the draws. For a split containing lengths $L_b$, its expected row-level event rate is
$\sum_bL_b\overline q_{L_b}/\sum_bL_b$.
Stationary probabilities alone omit the initial all-available condition. In particular, the sensor-shift dropout chain has stationary probability $0.4$, but its finite-week expected rate is smaller.

\begin{figure}[htbp]
\centering\includegraphics[width=\linewidth]{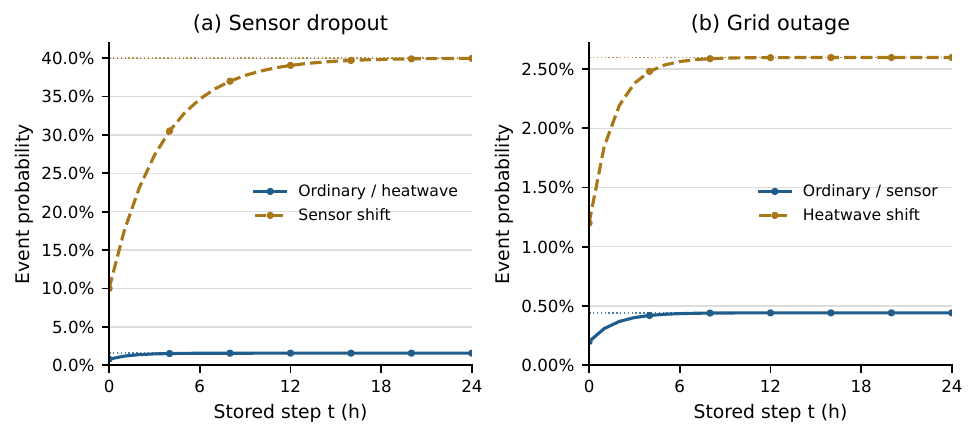}
\caption{Analytical event probabilities for the first 25 stored steps, starting from $X_{-1}=0$. Lines with markers show $q_t$ from Equation~\eqref{eq:markov}; dotted horizontal lines show the corresponding stationary probabilities. The two panels use different vertical ranges. Full 168-step probabilities and cumulative means are included in the companion data.}\label{fig:markovtransients}
\end{figure}
Figure~\ref{fig:markovtransients} shows how initialization affects the early event rates. For the sensor-shift chain, the first stored step has dropout probability $0.10$, followed by convergence toward $0.40$. Averaging over all 168 steps gives $0.392857\ldots$; the row-weighted split expectation additionally accounts for any truncated final trajectory.

\section{Reproducible data generation}\label{sec:systems}
\subsection{Logged and oracle views}
Each decision has one row in a logged table and one in a matched oracle table. Schema version 2.0 contains 30 logged fields and 32 oracle fields, with units and feature roles stored in Arrow metadata. The 15 context fields cover time, building characteristics, weather, tariff, carbon intensity, occupancy, grid availability, and sensor information. Action probabilities, outcomes, identifiers, and trajectory boundaries have separate roles.

The oracle table contains the current latent temperature, thermal parameters, heat components, cooling efficiency, sensor labels, and six outcomes for each action. It also records the action maximizing the serialized one-step reward, with the smallest index breaking ties. Row, building, and step identifiers link the two views. This structure supports ordinary training from the logged inputs and evaluation against the matched potential outcomes. The true next-temperature label is itself a simulator output; its placement in the logged table does not make it a noisy sensor measurement.

\subsection{Indexed simulation}\label{sec:repro}
Each pseudorandom input is indexed by building, seed, stream, and step. Uniform values are obtained from a 64-bit integer mixer, and normal values use a Box--Muller transformation. The streams specify each building's parameters and hourly disturbances independently of the order in which workers process batches. Appendix~\ref{app:indexing} gives the conversion, the coverage argument, and the numerical condition under which changing batch or worker layout preserves record values. This condition concerns identical numerical operations; compressed file bytes can depend on storage layout.

Simulation processes one bounded batch of buildings at a time and evaluates three action branches per hour. Its numerical work is $O(BH)$, where $B$ is the number of buildings. The two principal record buffers together require $254mH$ bytes for a batch of $m$ buildings. At $m=512$ and $H=168$, their allocation is 20.84 MiB per worker. Arrow conversion, compression, temporary arrays, and process overhead contribute additional memory; peak process memory is not measured in the experiments.

\subsection{Storage and validation}
Buildings are grouped into shards, and each shard writes separate nonempty Parquet files for each view and split. With $S$ buildings per shard,
\begin{equation}
 K=\left\lceil B/S\right\rceil,\qquad
 \#\mathrm{Parquet\ files}\leq10K.
 \label{eq:shards}
\end{equation}
Files use Zstandard compression. A committed shard record contains paths, row counts, file sizes, and checksums. Generation resumes from compatible committed shards, and finalization writes a complete manifest after checking the required coverage.

Validation checks schema, row coverage, split disjointness, trajectory continuity, probabilities, and file integrity. It also checks factual--potential agreement, the thermal and electrical equations, reward components, cooling order, sensor labels, and one-step oracle optimality. Reconstructing equations from exported float32 parameters requires numerical tolerances, whereas factual and selected potential outcomes admit exact exported equality. These checks assess consistency with the specified generator and preserve the connection between simulated trajectories and experimental statistics.

\section{Policy-evaluation methodology}\label{sec:ope}
\subsection{Target and information assumptions}
Let $X_i$ be the exported context and $R_i(k)$ the potential one-step reward. A target policy $\pi(k\mid X_i)$ is fixed independently of the evaluation sample, or trained on disjoint data and treated as fixed. For the $N_s$ rows in an evaluation split, the exact simulator target is
\begin{equation}
 \widehat V_{\mathrm{oracle}}^\pi
 =\frac1{N_s}\sum_{i=1}^{N_s}\sum_{k=0}^2\pi(k\mid X_i)R_i(k).
 \label{eq:oraclevalue}
\end{equation}
The contexts are generated by the logging policy $\mu$. A population analogue is
$V_\mu^\pi=N_s^{-1}\sum_i\E_\mu[\sum_k\pi(k\mid X_i)R_i(k)]$ for fixed evaluation lengths. The subscript $\mu$ identifies this logged-state distribution.

\begin{assumption}[Stochastic assignment model]\label{ass:assignment}
For each decision $i$, let $\mathcal F_i$ contain the pre-action history, exported context, all variables used by the logger, and the current potential rewards. Conditional on $\mathcal F_i$, action $A_i$ has categorical probabilities $\mu_i(k)>0$. These are the probabilities used in the evaluation weights. The observed reward satisfies $R_i=R_i(A_i)$, and the target probabilities are measurable with respect to the exported context.
\end{assumption}
The sampling results use the idealized randomized assignment in Assumption~\ref{ass:assignment}. The executable generator realizes this design with indexed pseudorandom draws; its finite-grid conversion is described in Appendix~\ref{app:indexing}.

In ordinary logging, the probabilities can be computed from the exported policy inputs. In latent-state logging, $\mathcal F_i$ also includes true temperature. The actual full-information probabilities are still supplied in the dataset. Correct weighting with those recorded probabilities is different from estimating a behavior policy using only the visible features.

\subsection{IPS, self-normalization, and positivity}
Define weights and estimators
\begin{equation}
 W_i=\frac{\pi(A_i\mid X_i)}{\mu_i(A_i)},\qquad
 \widehat V_{\mathrm{IPS}}=\frac{\sum_iW_iR_i}{N_s},\qquad
 \widehat V_{\mathrm{SNIPS}}=\frac{\sum_iW_iR_i}{\sum_iW_i}.
 \label{eq:estimators}
\end{equation}
SNIPS is defined when its denominator is positive. For deterministic target policies, only rows whose logged action matches the target receive nonzero weight.

\begin{theorem}[One-step importance-weighting identity]\label{thm:ips}
Under Assumption~\ref{ass:assignment}, with integrable weighted rewards,
\begin{equation}
 \E[W_iR_i\mid\mathcal F_i]=\sum_k\pi(k\mid X_i)R_i(k),
 \qquad \E[W_i\mid\mathcal F_i]=1.
 \label{eq:ipsidentity}
\end{equation}
For fixed evaluation lengths, $\E[\widehat V_{\mathrm{IPS}}]=V_\mu^\pi$ and
$\E[\widehat V_{\mathrm{IPS}}-\widehat V_{\mathrm{oracle}}^\pi]=0$.
\end{theorem}
\begin{proof}
Condition on $\mathcal F_i$ and sum over the categorical action:
\[
 \E[W_iR_i\mid\mathcal F_i]
 =\sum_k\mu_i(k)\frac{\pi(k\mid X_i)}{\mu_i(k)}R_i(k)
 =\sum_k\pi(k\mid X_i)R_i(k).
\]
Omitting rewards yields $\sum_k\pi(k\mid X_i)=1$. Take unconditional expectations, sum over rows, and divide by fixed $N_s$. Apply the definition of the oracle average for the final statement. Independence between hours is unnecessary for this expectation identity.
\end{proof}
The conditioning information is available for the current assignment. Including later states would generally change the action law because those states depend on previous actions.

\begin{proposition}[Exploration and a second-moment envelope]\label{prop:positivity}
For the probability mixture in Equation~\eqref{eq:policy}, $\mu_i(k)\geq\epsilon/3$. Hence $0\leq W_i\leq3/\epsilon$ and, under Assumption~\ref{ass:assignment},
\begin{equation}
 \E[(W_iR_i)^2\mid\mathcal F_i]
 \leq\frac3\epsilon\sum_k\pi(k\mid X_i)R_i(k)^2.
 \label{eq:moment}
\end{equation}
\end{proposition}
\begin{proof}
The softmax contribution is nonnegative, establishing the lower bound. Since $0\leq\pi\leq1$, the weight is bounded by $3/\epsilon$. Direct summation gives
$\E[(W_iR_i)^2\mid\mathcal F_i]=\sum_k\pi(k\mid X_i)^2R_i(k)^2/\mu_i(k)$.
Use $\pi^2\leq\pi$ and $1/\mu\leq3/\epsilon$.
\end{proof}
Increasing exploration tightens this worst-case envelope for fixed potential rewards. It also changes action sequences, future temperatures, and the distribution of rewards. A monotone decrease in empirical estimation error does not follow.

SNIPS divides the weighted reward sum by the observed weight sum. Under i.i.d. building clusters, positive expected cluster length, integrable target rewards, and trajectory lengths fixed before action assignment, it converges to the row-weighted population value. Theorem~\ref{thm:snips} in Appendix~\ref{app:snips} states and proves this result. Serial dependence within buildings is allowed; the ratio can still have finite-sample bias.

\subsection{Uncertainty and paired oracle errors}
For building $b$ with $L_b$ evaluated rows, let $A_b=\sum_tW_{bt}R_{bt}$, $B_b=\sum_tW_{bt}$, and $C_b=\sum_t\sum_k\pi(k\mid X_{bt})R_{bt}(k)$. The ratio formula below uses denominator totals $B_b$ for SNIPS; substitute $L_b$ for IPS. For a generic ratio estimator $\widehat\theta=\sum_b A_b/\sum_b B_b$ across $J>1$ buildings, the implemented cluster standard-error form is
\begin{equation}
 \widehat{\mathrm{SE}}_{\mathrm{cl}}(\widehat\theta)
 =\frac{\sqrt{\frac{J}{J-1}\sum_b(A_b-\widehat\theta B_b)^2}}
 {|\sum_bB_b|}.
 \label{eq:clusterse}
\end{equation}
This follows by linearizing the ratio of cluster means; Appendix~\ref{app:uncertainty} gives the derivation. Its ratio-of-means derivation uses i.i.d. clusters, finite second moments, and a positive limiting denominator~\cite{cameron2015}. Serially correlated hours do not provide $N_s$ independent replicates.

An estimator and its oracle average use the same trajectories, so their errors require paired calculations. Set $N_s=\sum_bL_b$, $S_W=\sum_bB_b$, $\widehat v_O=\sum_bC_b/N_s$, and $\widehat\delta_I=\widehat v_I-\widehat v_O$. The cluster influences are
\begin{align}
 \psi_{I,b}&=\frac{A_b-C_b-\widehat\delta_I L_b}{N_s},\label{eq:paired_ips}\\
 \psi_{S,b}&=\frac{A_b-\widehat v_S B_b}{S_W}
             -\frac{C_b-\widehat v_O L_b}{N_s}.
 \label{eq:paired}
\end{align}
The paired standard error is $\sqrt{J/(J-1)\sum_b\psi_b^2}$. This retains covariance between the estimator and oracle instead of adding two marginal variances. The experiments also report the diagnostic
$\mathrm{ESS}_W=(\sum_iW_i)^2/\sum_iW_i^2$. It describes weight concentration; the cluster calculation separately addresses within-building dependence.

\section{Experimental design}\label{sec:experiments}
\subsection{Datasets and comparison groups}
The scientific study uses ThermoShift 0.1.0 with schema 2.0. Each dataset contains $N=1{,}000{,}000$ decisions, with $H=168$, batch size 512 buildings, shard size 4,096 buildings, Zstandard level 3, and the default reward weights. There are 5,953 buildings per dataset, including a final 64-hour trajectory. Seeds $11,23,37,53,71$ are crossed with exploration levels $0.05,0.15,0.50$ and ordinary or latent-state logging, giving 30 datasets. The accompanying protocol file defines these settings.

Prediction uses the five ordinary-logging datasets at $\epsilon=0.15$. Policy evaluation uses all 30 datasets and every row in each of the three test domains, giving 90 policy records.

\subsection{Prediction protocol}
Three fixed baselines predict the true end-of-hour temperature from the logged context and action. Persistence returns the last available sensor reading. Ridge regression uses median imputation with missingness indicators, feature standardization, and penalty parameter 1.0. Histogram gradient boosting uses 120 iterations, at most 31 leaf nodes, learning rate 0.08, random state 42, and disabled early stopping. It handles missing values natively.

The learned models receive the 15 context fields and action, with hour replaced by sine and cosine, giving 17 input columns before ridge's imputation indicators. Identifiers, propensities, outcome fields, and oracle variables are excluded from the inputs. The target is the exported simulated true next temperature. This supervised task therefore assumes ground-truth temperature labels during training, even though its inputs contain corrupted measurements.

The first 100,000 training rows in manifest order form the training sample. Each evaluation split contributes at most its first 100,000 rows. The sampling rule is deterministic and preserves the manifest's building order; its final included building can be partial. Training and evaluation buildings are disjoint. Hyperparameters are shared across seeds and domains, and validation scores are reported without using them to select a model. For targets $y_i$ and predictions $\widehat y_i$,
\begin{equation}
 \mathrm{MAE}=\frac1n\sum_i|\widehat y_i-y_i|,\qquad
 \mathrm{RMSE}=\sqrt{\frac1n\sum_i(\widehat y_i-y_i)^2}.
 \label{eq:predictionmetrics}
\end{equation}
Metrics use float64 calculations from the exported targets. Results are the unweighted mean and sample standard deviation of the five seed-level metrics.

\subsection{Policy-evaluation protocol}
The target is a fixed threshold policy based on the retained sensor reading and setpoint. With their difference denoted by $d_i$, it chooses
\begin{equation}
 k_\pi(X_i)=\begin{cases}
 2,&d_i>1.5,\\
 1,&-0.3<d_i\leq1.5,\\
 0,&d_i\leq-0.3.
 \end{cases}
 \label{eq:targetpolicy}
\end{equation}
The difference and threshold comparisons use the exported float32 arrays. IPS and SNIPS use the stored float64 selected-action probabilities, including the full-information probabilities in latent-state logging. The oracle value selects this target policy's potential reward at every logged state; it is distinct from choosing the best oracle action on each row.

We report absolute estimation error, signed error, and weight ESS. Paired building-cluster standard errors quantify uncertainty in the estimator--oracle difference under the assumptions in Section~\ref{sec:ope}. The five-seed summaries describe variation across runs. The study does not estimate nominal confidence-interval coverage from those five repetitions.

\subsection{Generation timing}
Six generation configurations each have three repetitions. At five million decisions, requested worker counts are $1,2,4,8$; at four workers, sizes are one, five, and ten million decisions. Trials use seed 42 and execute sequentially in an order shuffled with seed 20260910. Each starts in a fresh child process and temporary dataset directory. Configuration initialization precedes timing. The generation timer includes simulation, Parquet writing, and finalization; full validation is timed separately.

The recorded environment is Linux with Python 3.12.14, NumPy 2.3.5, PyArrow 25.0.1, scikit-learn 1.8.0, SciPy 1.17.0, and pandas 2.2.3. The host reports an AMD EPYC 9V74 processor. Process affinity covers nine logical CPUs, with a cgroup quota equivalent to eight cores and a 14 GiB memory limit. Numerical-library threads are limited to one per timing process and two per scientific process. Arrow CPU and I/O thread settings are one in the driver. The environment is shared, so results characterize the recorded runs rather than dedicated-server capacity.

\section{Results}\label{sec:results}
\subsection{Distribution shifts and action responses}
\begin{table}[htbp]
\centering\small
\caption{Split profiles at $\epsilon=0.15$ with observable-context logging, averaged equally over five seeds. Outdoor temperature is mean $\pm$ sample SD across seeds in $^\circ$C. Event columns show observed / expected percentages; expectation uses the finite-length Markov formula, including the truncated final trajectory.}\label{tab:profiles}
\begin{tabular}{lrrrr}
\toprule
Split & Mean rows & Outdoor ($^\circ$C) & Dropout (\%) & Outage (\%) \\
\midrule
Train & 704,811 & $28.99 \pm 0.02$ & 1.55 / 1.57 & 0.44 / 0.44 \\
Validation & 92,938 & $29.00 \pm 0.06$ & 1.57 / 1.57 & 0.45 / 0.44 \\
Test & 95,504 & $28.98 \pm 0.09$ & 1.64 / 1.57 & 0.44 / 0.44 \\
Heatwave & 55,541 & $37.01 \pm 0.14$ & 1.68 / 1.57 & 2.53 / 2.58 \\
Sensor & 51,206 & $28.99 \pm 0.08$ & 39.24 / 39.29 & 0.45 / 0.44 \\
\bottomrule
\end{tabular}
\end{table}

Table~\ref{tab:profiles} summarizes the five ordinary-logging datasets at $\epsilon=0.15$. The heatwave domain has a higher mean outdoor temperature and outage rate. The sensor domain has a much higher missing-reading rate, consistent with the finite-horizon dropout expectation of approximately 39.29\%. The expected rates incorporate the initially available state and any truncated trajectory. They provide a reference for the observed profiles, while the difference between a realized rate and its expectation reflects the finite collection of trajectories.

\begin{figure}[H]
\centering\includegraphics[width=.96\linewidth]{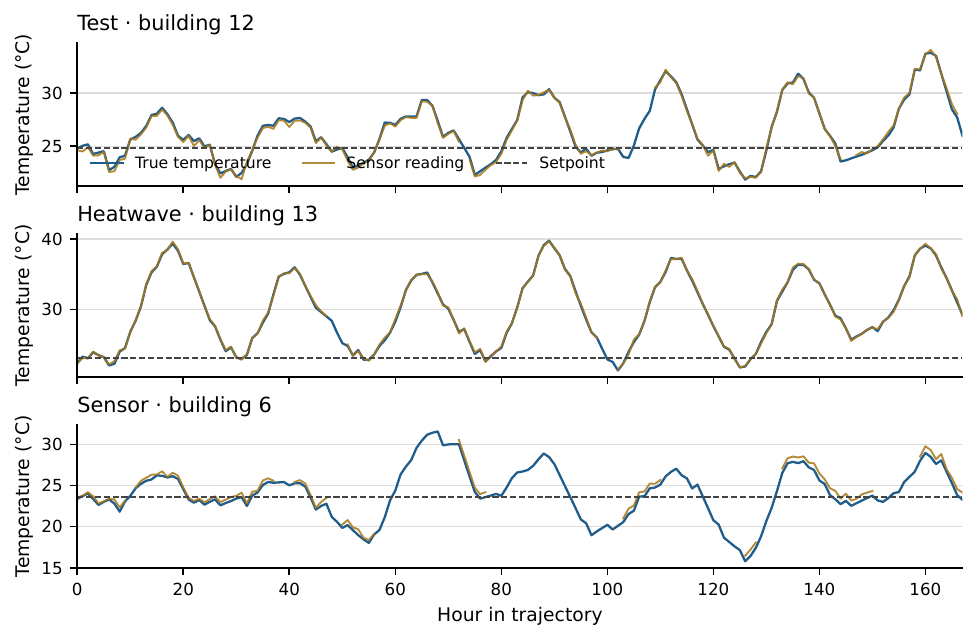}
\caption{Example trajectories at seed 11, $\epsilon=0.15$, and ordinary logging. Each panel uses the smallest building identifier in its test domain. Gaps in the sensor curve represent missing readings. The panels contain different buildings, so their levels are illustrative domain examples rather than matched cross-domain effects.}\label{fig:trajectories}
\end{figure}
Figure~\ref{fig:trajectories} shows the relationship between latent temperature, sensor readings, and setpoint over a week. Missingness affects the information available to both the logger and prediction model. Drift can also change the logger's actions and the subsequent true temperature, so the sensor-shift scenario can alter physical trajectories as well as measurement quality.

\begin{figure}[H]
\centering\includegraphics[width=\linewidth]{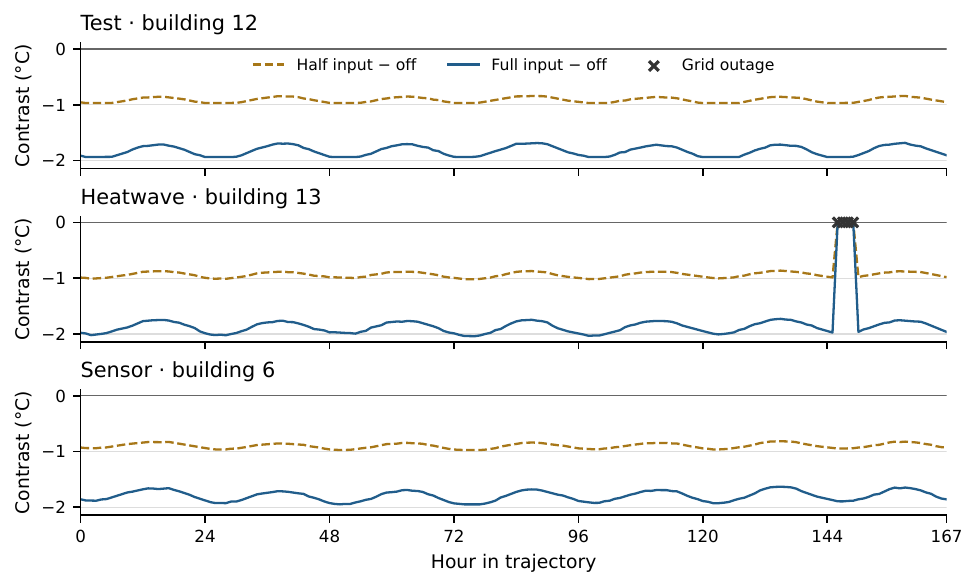}
\caption{Matched one-step temperature effects for the same buildings as Figure~\ref{fig:trajectories}. Curves subtract the off-action outcome from the half- and full-cooling outcomes at each logged state. Crosses mark outages, when the effects are zero. All panels share a vertical scale.}\label{fig:actioncontrasts}
\end{figure}
The paired branches isolate the action effect within each simulated decision (Figure~\ref{fig:actioncontrasts}). Full cooling has twice the temperature contrast of half cooling in real arithmetic, and outages eliminate both contrasts. Exported differences retain the relation up to float32 rounding. Reward need not follow this ordering because electricity use and endpoint discomfort contribute jointly to the objective.

\FloatBarrier
\subsection{Prediction under weather and sensor shift}
\begin{table}[htbp]
\centering\small
\caption{Next-temperature prediction on held-out buildings. Entries are mean $\pm$ sample SD over five seeds, in $^\circ$C. Models use 100,000 training rows and at most 100,000 evaluation rows per split and seed; all exact cohort sizes are in the companion data.}\label{tab:regression}
\begin{tabular}{llrr}
\toprule
Split & Model & MAE ($^\circ$C) & RMSE ($^\circ$C) \\
\midrule
Validation & Persistence & $0.702 \pm 0.003$ & $0.914 \pm 0.005$ \\
Validation & Ridge & $0.277 \pm 0.002$ & $0.389 \pm 0.006$ \\
Validation & Gradient boosting & $0.269 \pm 0.004$ & $0.372 \pm 0.008$ \\
Test & Persistence & $0.705 \pm 0.005$ & $0.923 \pm 0.008$ \\
Test & Ridge & $0.280 \pm 0.001$ & $0.398 \pm 0.008$ \\
Test & Gradient boosting & $0.271 \pm 0.003$ & $0.378 \pm 0.006$ \\
Heatwave & Persistence & $0.722 \pm 0.007$ & $0.911 \pm 0.011$ \\
Heatwave & Ridge & $0.355 \pm 0.009$ & $0.505 \pm 0.014$ \\
Heatwave & Gradient boosting & $0.619 \pm 0.057$ & $1.190 \pm 0.116$ \\
Sensor & Persistence & $2.465 \pm 0.034$ & $3.767 \pm 0.048$ \\
Sensor & Ridge & $1.985 \pm 0.057$ & $3.172 \pm 0.135$ \\
Sensor & Gradient boosting & $1.766 \pm 0.039$ & $2.755 \pm 0.060$ \\
\bottomrule
\end{tabular}
\end{table}

\begin{figure}[htbp]
\centering\includegraphics[width=\linewidth]{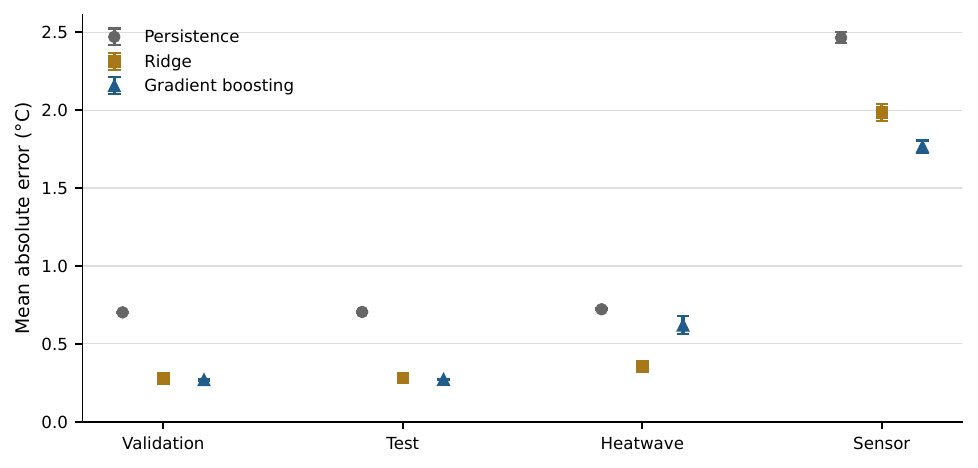}
\caption{Next-temperature MAE on held-out building splits. Markers show means across five seeds and bars show $\pm$ one sample standard deviation. Within a seed and split, all methods use the same evaluation rows.}\label{fig:prediction}
\end{figure}
Gradient boosting has the lowest mean ordinary-test MAE, \GBTestMAE\degreeC, compared with \RidgeTestMAE\degreeC\ for ridge and \PersistenceTestMAE\degreeC\ for persistence (Table~\ref{tab:regression}). The ordering changes under heatwave conditions: ridge reaches \RidgeHeatMAE\degreeC, while gradient boosting reaches \GBHeatMAE\degreeC. Thus the small ordinary-test advantage of gradient boosting does not carry over to this shifted domain.

Sensor shift produces the largest errors for every model. Gradient boosting remains the best of the three baselines, but its MAE rises to \GBSensorMAE\degreeC, or \GBSensorRatio\ times its ordinary-test mean. Ridge and persistence reach \RidgeSensorMAE\degreeC\ and \PersistenceSensorMAE\degreeC, respectively. The retained reading and sensor-age inputs provide information about missing observations, but they do not directly reveal the latent drift. These results quantify robustness for the specified feature set, training sample, and shifts; they do not identify the separate contribution of each component of a compound shift.

\FloatBarrier
\subsection{One-step policy estimation}
\begin{table}[htbp]
\centering\small
\caption{One-step threshold-policy evaluation at $\epsilon=0.15$ with observable-context logging. Entries are mean $\pm$ sample SD over five seeds. Estimation error is absolute distance from the matched oracle value; rewards use currency-equivalent units. Weight ESS is a weight-concentration diagnostic, expressed as a percentage of rows, and does not adjust for serial dependence.}\label{tab:policy}
\begin{tabular}{lrrrr}
\toprule
Split & Oracle value & IPS abs. error & SNIPS abs. error & ESS (\%) \\
\midrule
Test & $-0.632 \pm 0.019$ & $0.0021 \pm 0.0009$ & $0.0019 \pm 0.0016$ & $54.5 \pm 0.2$ \\
Heatwave & $-3.497 \pm 0.252$ & $0.0280 \pm 0.0162$ & $0.0257 \pm 0.0173$ & $54.5 \pm 0.2$ \\
Sensor & $-1.863 \pm 0.048$ & $0.0122 \pm 0.0077$ & $0.0081 \pm 0.0069$ & $55.0 \pm 0.3$ \\
\bottomrule
\end{tabular}
\end{table}

At the default configuration, mean absolute IPS error increases from \IPSTestAbsError\ reward units on the ordinary test to \IPSHeatAbsError\ under heatwave conditions and \IPSSensorAbsError\ under sensor shift. Corresponding SNIPS errors are \SNIPSTestAbsError, \SNIPSHeatAbsError, and \SNIPSSensorAbsError\ (Table~\ref{tab:policy}). The target policy's mean oracle reward also varies substantially across domains. Absolute errors should therefore be read alongside the reward scale rather than as a common relative accuracy measure.

Weight ESS is approximately 54--55\% of the row count in these default tests. Similar weight concentration across domains does not imply similar reward-estimation error: the weighted reward distribution also enters the estimator's variability. The paired standard errors account for the covariance between each estimate and its oracle on the same buildings.

\begin{figure}[htbp]
\centering\includegraphics[width=\linewidth]{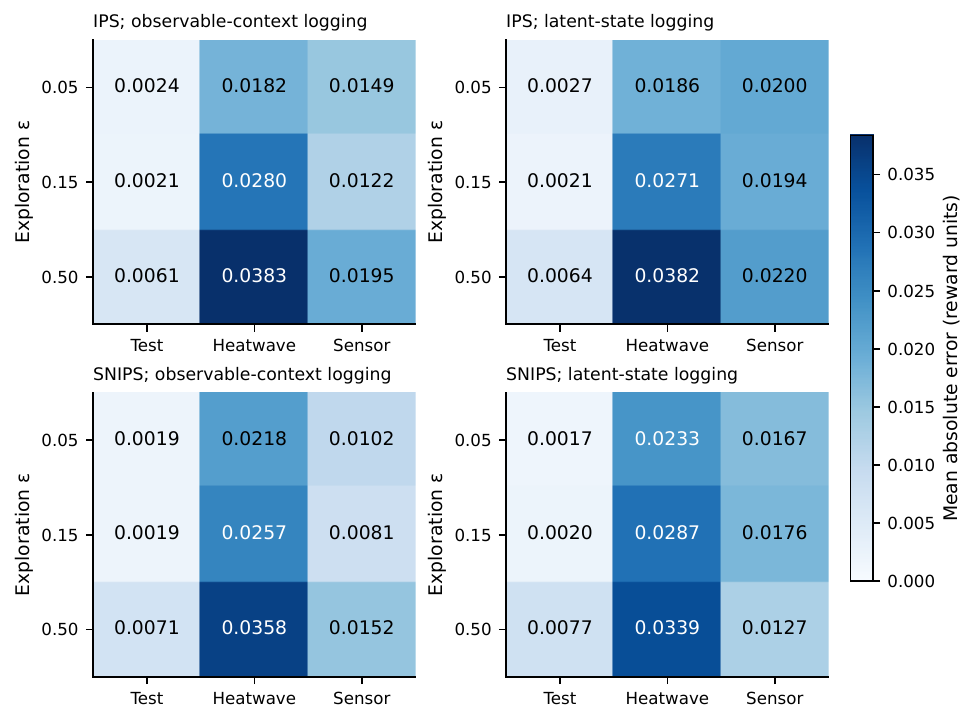}
\caption{Mean absolute IPS and SNIPS error over five seeds for each exploration level, test domain, and logger. All panels share a color scale in reward units. Both loggers supply the actual full-information probabilities used by the action sampler.}\label{fig:ablation}
\end{figure}
Across the full ablation, increasing exploration does not monotonically decrease observed error (Figure~\ref{fig:ablation}). Exploration improves the worst-case propensity bound, but also changes actions, temperatures, and rewards along the trajectory. The bound in Proposition~\ref{prop:positivity} therefore supplies an overlap guarantee without ordering these empirical error cells.

Latent-state logging changes the information used to select actions while retaining the associated probabilities. Its results show how known-propensity estimators behave under that action mechanism and its induced trajectories. Evaluating a propensity model estimated only from visible features would require an additional experiment.

\begin{figure}[htbp]
\centering\includegraphics[width=\linewidth]{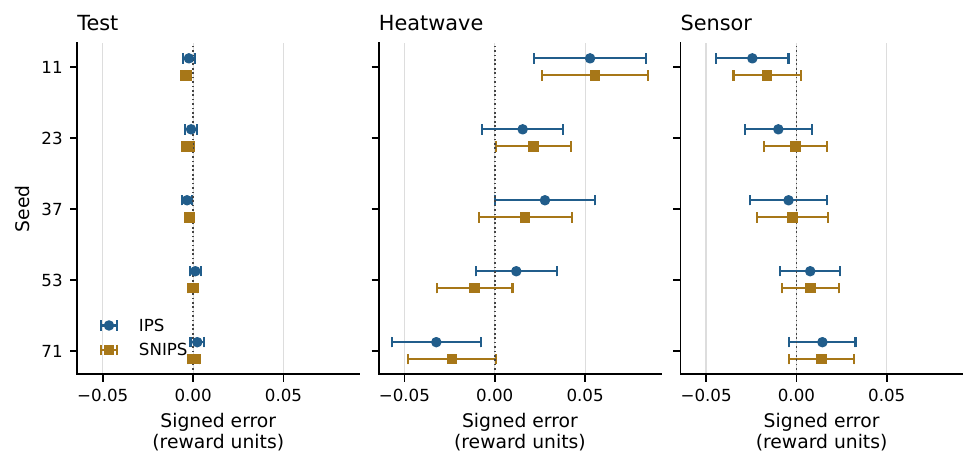}
\caption{Signed policy-value error at $\epsilon=0.15$ under ordinary logging. Each marker represents one seed; bars show $\pm$ one paired building-cluster standard error from Equations~\eqref{eq:paired_ips}--\eqref{eq:paired}. The common horizontal scale permits comparison across domains, and the dotted line indicates zero error.}\label{fig:pairederrors}
\end{figure}
Figure~\ref{fig:pairederrors} retains the direction of the errors and shows their paired uncertainty. These bars describe the cluster-based sampling approximation within each run. The sample standard deviations in Table~\ref{tab:policy} instead describe variation across the five runs.

\FloatBarrier
\subsection{Generation performance}
\begin{table}[htbp]
\centering\small
\caption{Generation and subsequent full validation in a shared Linux environment. Each row summarizes three fresh processes. Time is wall time in seconds; storage is decimal GB for both views. Parentheses give active generation workers, limited by shard count. Initialization is outside the generation timer; finalization is inside it.}\label{tab:performance}
\begin{tabular}{rrrrrrr}
\toprule
Decisions (M) & Workers & Gen. median & Gen. range & Valid. median & GB & Files \\
\midrule
1 & 4 (2) & 4.11 & [4.09, 4.38] & 1.93 & 0.200 & 20 \\
5 & 1 (1) & 25.11 & [23.54, 25.98] & 6.85 & 1.000 & 80 \\
5 & 2 (2) & 15.34 & [15.18, 15.38] & 7.05 & 1.000 & 80 \\
5 & 4 (4) & 8.74 & [8.67, 8.99] & 7.45 & 1.000 & 80 \\
5 & 8 (8) & 6.16 & [6.13, 6.73] & 7.26 & 1.000 & 80 \\
10 & 4 (4) & 16.46 & [16.44, 17.89] & 14.07 & 2.000 & 150 \\
\bottomrule
\end{tabular}
\end{table}

\begin{figure}[htbp]
\centering\includegraphics[width=\linewidth]{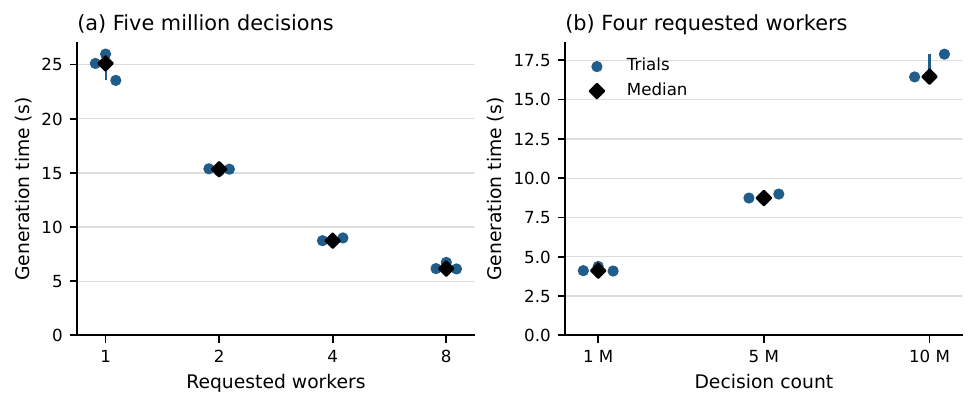}
\caption{Generation wall time across 18 trials. Dots show individual repetitions, diamonds show medians, and vertical segments show observed min--max ranges. At one million decisions there are only two shards, so at most two generation workers can be active.}\label{fig:systems}
\end{figure}
For five million decisions, median generation time decreases from \OneWorkerSeconds\ seconds with one worker to \FourWorkerSeconds\ seconds with four and \EightWorkerSeconds\ seconds with eight. These are speedups of \FourWorkerSpeedup\ and \EightWorkerSpeedup, computed as ratios of medians. Ten million decisions require a median \TenMSeconds\ seconds with four workers and produce \TenMGB\ decimal GB across both views (Table~\ref{tab:performance}). A decision contributes one logged row and one oracle row, so stored row count is twice decision count.

The timing ranges describe variability across the three measured repetitions. Available shard parallelism limits the smallest configuration; startup, finalization, and storage work also contribute to the measured runtime. The trials establish throughput through ten million decisions. Larger-scale runtime, peak memory, and recovery behavior remain separate measurement questions.

\section{Discussion}
ThermoShift separates three quantities that are easily conflated in control logs: predictive error under the logging distribution, the one-step effect of changing an action, and policy value at the states the logger visits. The prediction results demonstrate sensitivity to both weather and sensor conditions. Matched action outcomes make the intervention effect available directly, and the policy experiments measure how well importance weighting recovers a specified one-step target. Together, these tasks provide a controlled setting for evaluating methods with different information requirements.

The RC dynamics, standard importance-weighting identities, and cluster variance calculations serve as analytical foundations for the benchmark. Its contribution is their integration with explicit shifts, matched outcome storage, and reproducible trajectories. The present baseline comparisons assess this construction; comparisons with additional learning methods or independently developed simulators would be needed to establish broader performance rankings.

Physical interpretation depends on the model's scope. The single thermal state omits humidity, ventilation dynamics, interacting zones, equipment cycling, and additional thermal storage. Cooling operates at a fixed input throughout each hour without a thermostat cutoff or hard temperature bound. Across the five default datasets, the sensor-test trajectories include a recorded temperature as low as $\SensorMinimumTemp$\degreeC. Such behavior exposes the consequences of exploration and corrupted feedback in this unconstrained model, but it also shows why the parameterization should not be treated as a calibrated population of occupied buildings. Relating the benchmark to measured operation requires parameter identification, realistic actuator constraints, and external validation.

The data and evaluation protocols impose further boundaries. True next-temperature labels are supplied by the simulator, whereas a field dataset may provide only corrupted measurements. Heatwave and sensor scenarios each modify several parts of the generating process, and their test groups contain different buildings. Their score differences therefore describe compound domain shifts. The million-decision datasets contain 5,953 trajectories, and prediction fits use deterministic 100,000-row prefixes; the number of hourly rows is not the number of independent buildings. Cluster calculations address within-trajectory dependence under an idealized population model. Indexed pseudorandom determinism alone does not establish statistical independence across buildings or seeds.

One-step oracle values are useful because every candidate action is evaluated at a common current state. A controller deployed over multiple hours would change the subsequent state distribution. Its cumulative value requires sequential evaluation or new policy rollouts~\cite{jiang2016}. Likewise, the latent-state logging experiment retains the true probabilities and therefore does not test recovery of unknown confounded propensities. Natural extensions are history-based prediction, doubly robust one-step evaluation, component-wise shift ablations, and sequential control with explicitly constrained equipment.

\section{Conclusion}
ThermoShift provides reproducible cooling trajectories with explicit weather and sensor shifts, recorded action probabilities, and matched one-step outcomes. The analytical model establishes thermal response times, action ordering, and transient fault rates, while the evaluation framework defines a logged-state policy target and its uncertainty. Experiments across five seeds show a change in predictor ranking under heatwave conditions and a substantial increase in error under sensor shift. Known-propensity IPS and SNIPS can be compared directly with their matched oracle, and measured generation scales to ten million decisions. The resulting benchmark supports controlled study of prediction and one-step policy evaluation while keeping the simulator's assumptions and available information explicit.

\FloatBarrier
\clearpage
\bibliographystyle{unsrtnat}
\begingroup\small\raggedright
\setlength{\bibsep}{3pt}
\bibliography{references}
\endgroup
\clearpage
\appendix
\small
\section{Complete hourly forcing rules}\label{app:forcing}
This appendix supplies the remaining constants used by the source version studied here. Subscripts $b,t$ are suppressed where unambiguous. All temperatures are in degrees Celsius and each interval lasts one hour.

\subsection{Time, building type, and occupancy}
A building is office-like when $U_2<0.35$ and residential-like otherwise. Its initial weekday is $d_0=\lfloor7U_{10}\rfloor$, with Monday encoded as zero; $d_t=(d_0+\lfloor t/24\rfloor)\bmod7$. Office-like active periods require $d_t<5$ and $8\leq h_t<18$. Residential-like active periods satisfy $h_t<9$, $h_t\geq17$, or $d_t\geq5$. Let $v_t$ denote this activity flag. Occupancy is
\begin{equation}
 o_t=n\ind\{U_{103,t}<0.92v_t+0.18(1-v_t)\},\qquad
 \ell_t=0.003A\left(0.35+0.65\frac{o_t}{n}\right).
\end{equation}
Population $n\geq1$ makes the ratio well defined. Requested background load becomes served electricity only when the grid is available. Occupant heat remains present during an outage.

\subsection{Solar, price, emissions, and outages}
Define the solar shape
\begin{equation}
 s_t=\begin{cases}
 \max[0,\sin(\pi(h_t-6)/12)],&6\leq h_t\leq18,\\
 0,&\text{otherwise}.
 \end{cases}
\end{equation}
Irradiance is $I_t=s_t(550+350U_{102,t})$ W/m$^2$. Price and carbon intensity are
\begin{align}
 p_t&=\clip\big(0.10+0.14\ind\{16\leq h_t<21\}
           +0.003\max(T_t^{\mathrm{out}}-30,0)+0.01Z_{105,t},0.04,0.65\big),\\
 c_t&=\clip\big(0.42-0.16s_t+0.10\ind\{17\leq h_t<22\}
           +0.025Z_{106,t},0.10,0.85\big).
\end{align}
The outage chain is initially zero. At each step it persists with probability $0.55$ if already active; otherwise it enters with probability $0.012$ in the heatwave split and $0.002$ elsewhere. The update uses $U_{104,t}$, and $g_t$ is one minus the updated outage indicator. Thus the first decision already has a nonzero probability of an outage. The sensor-dropout update follows the analogous rule with $U_{107,t}$ and the probabilities in Section~\ref{sec:model}.

\subsection{Ordering of one simulation step}
For each building-hour the implementation updates weather, computes solar and occupancy, transitions the outage chain, computes price and carbon intensity, transitions dropout, and updates the retained sensor reading and its age. It then calculates logging probabilities and samples the action. Efficiency and the heat components determine all three outcome branches. Logged and oracle fields are populated, after which the selected temperature branch becomes the next true state. Exogenous process heat uses $Z_{110,t}$ and is shared by the three branches. Sensor-fault labels are true during dropout or when the absolute \emph{serialized} bias exceeds $0.75$ degrees.

\subsection{Integer indexing and pseudorandom conversion}
All integer mixing uses unsigned 64-bit modular arithmetic. For seed $s$, stream $j$, and step $t$, the key is
\[
 K=(s\,\mathtt{D2B74407B1CE6E93}+j\,\mathtt{CA5A826395121157}
       +t\,\mathtt{9E3779B97F4A7C15})\bmod2^{64},
\]
where constants are hexadecimal. The mixer applied to $b\mathbin{\mathrm{xor}}K$ is
\begin{lstlisting}[language=Python]
x = x + 0x9E3779B97F4A7C15
x = (x ^ (x >> 30)) * 0xBF58476D1CE4E5B9
x = (x ^ (x >> 27)) * 0x94D049BB133111EB
x = x ^ (x >> 31)
\end{lstlisting}
Each operation is interpreted modulo $2^{64}$. Equation~\eqref{eq:random} maps its result to a uniform midpoint. A normal stream $j$ uses uniform streams $1000+2j$ and $1001+2j$ in the Box--Muller expression. Building split assignment instead uses the mixed value of $b\mathbin{\mathrm{xor}}s$ modulo 100. The seed range in the public configuration is $0\leq s<2^{32}$.

The categorical sampler compares a uniform midpoint with the first two cumulative probabilities and counts how many thresholds it exceeds. Real-arithmetic categorical identities describe the idealized continuous-uniform construction. Finite-grid sampling and floating-point probability arithmetic introduce numerical discretization, even when the stored float64 probabilities faithfully record the sampler inputs.

\section{Derivation of cluster and paired standard errors}\label{app:uncertainty}
For independent identically distributed clusters, let $\overline A=J^{-1}\sum_bA_b$ and $\overline B=J^{-1}\sum_bB_b$. A first-order Taylor expansion of $f(a,b)=a/b$ about $(\E A_b,\E B_b)$ gives the influence numerator $A_b-\theta B_b$ divided by $\E B_b$. Evaluating at the sample ratio yields centered residuals $e_b=A_b-\widehat\theta B_b$ with $\sum_be_b=0$. The plug-in variance contribution for the mean influence numerator is
\[
 \widehat{\mathcal V}_e
 =\frac{1}{J(J-1)}\sum_be_b^2.
\]
Dividing by $\overline B^2=(\sum_bB_b)^2/J^2$ produces
\[
 \widehat{\operatorname{Var}}(\widehat\theta)
 =\frac{J}{J-1}\frac{\sum_be_b^2}{(\sum_bB_b)^2},
\]
whose square root is Equation~\eqref{eq:clusterse}. For IPS, the denominator totals are $L_b$; for SNIPS, they are the weight totals $B_b$. This is an asymptotic variance approximation under finite second moments, not an exact finite-sample distribution.

For IPS minus oracle, both averages share denominator $N_s$. Treat $A_b-C_b$ as the numerator total and linearize once to obtain $\psi_{I,b}$ in Equation~\eqref{eq:paired_ips}. For SNIPS minus oracle, subtract the two linearized cluster influences before squaring. Expanding $\sum_b(\psi_{S,b})^2$ includes the negative twice-covariance term. Omitting that term would answer a different uncertainty question.

\section{Indexed generation and storage bounds}\label{app:indexing}
Pseudorandom uniform variates are deterministic functions of building identifier, seed, stream, and step. The generator applies a SplitMix64-style integer mixer to a key and the building identifier~\cite{steele2014}. For mixed integer $v$, the exported computation uses
\begin{equation}
 U=\frac{(v\mathbin{\gg}12)+1/2}{2^{52}},\qquad
 Z=\sqrt{-2\log U_1}\cos(2\pi U_2).
 \label{eq:random}
\end{equation}
The midpoints put $U$ strictly inside $(0,1)$, so the logarithm is defined. Normal and action streams have separate indices. Exact key constants and stream assignments are retained in the bundled source.

\begin{proposition}[Coverage and scheduling invariance]\label{prop:coverage}
Equations~\eqref{eq:lengths} assign every identifier in $\{0,\ldots,N-1\}$ to exactly one stored building-step pair. For fixed scientific configuration and indexed draws, assume each per-building numerical operation has the same result regardless of its position in a batch or the batch length. Then changing batch size, shard scheduling, or worker count leaves the simulated per-row values unchanged after ordering by row identifier.
\end{proposition}
\begin{proof}
For any $i\in\{0,\ldots,N-1\}$, Euclidean division gives a unique pair $b=\lfloor i/H\rfloor$, $t=i-bH$ with $0\leq t<H$. The inequality $i<N$ gives $t<L_b$. Conversely, every valid stored pair maps into that identifier set, proving the bijection. For scheduling invariance, building parameters and initial states depend only on fixed indexed draws and the stipulated numerical operations. If a building's state at step $t$ is unchanged, its next indexed disturbances, observation, logging probabilities, sampled action, and thermal branch computations are unchanged. Induction establishes equal trajectories; grouping those trajectories into different batches or shards does not change the per-row computation.
\end{proof}
This is a statement about record values, not identical compressed file bytes under different batch or shard layouts. The numerical-operation assumption is automatic in real arithmetic. In software, transcendental functions and vectorized execution paths require checks in the intended runtime; fixed package versions alone are not a proof of every possible batching layout. Indexed determinism does not prove statistical independence between pseudorandom streams or between seeds.

\subsection{Generation work and record-buffer storage}
Simulation evaluates $BH<N+H$ building-hours, including any unexported padding in the last trajectory, with three fixed action branches per hour. Its numerical work is therefore $O(BH)$. A batch of $m$ buildings allocates logged and oracle NumPy record buffers with respectively 124 and 130 bytes per decision. The combined principal allocation is exactly
\begin{equation}
 M_{\mathrm{records}}=254mH\ \text{bytes}.
 \label{eq:memory}
\end{equation}
At $m=512$ and $H=168$, this is $21{,}848{,}064$ bytes, approximately $20.84$ MiB per worker. This calculation covers those two buffers only. Arrow conversions, filtered tables, compression, temporary arrays, process overhead, and writer metadata add memory. Shard inventories also grow with the number of shards, and some shard checks allocate arrays proportional to shard size. Equation~\eqref{eq:memory} is not a measurement or a bound on whole-process peak RSS.

\section{Consistency of self-normalized evaluation}\label{app:snips}
\begin{theorem}[Cluster-level consistency of SNIPS]\label{thm:snips}
Consider independent identically distributed building clusters indexed by $b$, with positive lengths $L_b$ and totals
$A_b=\sum_tW_{bt}R_{bt}$, $B_b=\sum_tW_{bt}$, and
$C_b=\sum_t\sum_k\pi(k\mid X_{bt})R_{bt}(k)$.
Suppose $L_b$ is fixed before the cluster's action draws and is included in every relevant $\mathcal F_{bt}$; Assumption~\ref{ass:assignment} continues to hold with this information. Assume $0<\E[L_b]<\infty$ and
\[
 \E\!\left[\sum_{t=0}^{L_b-1}\sum_k\pi(k\mid X_{bt})|R_{bt}(k)|\right]<\infty.
\]
These conditions imply finite first absolute moments for $A_b,B_b,C_b$. As the number of clusters grows,
\begin{equation}
 \frac{\sum_b A_b}{\sum_b B_b}
 \xrightarrow{\mathrm{a.s.}}
 \frac{\E[C_b]}{\E[L_b]}.
 \label{eq:snipslimit}
\end{equation}
\end{theorem}
\begin{proof}
Conditioning on the predetermined length preserves the assignment law. Apply Theorem~\ref{thm:ips} to each included row. The stated absolute-moment condition justifies exchanging expectation and summation for rewards; nonnegativity does so for weights. This gives
$\E[A_b]=\E[C_b]$ and $\E[B_b]=\E[L_b]$.
The strong law gives convergence of the two cluster averages. Their limiting denominator is positive, so the ratio converges almost surely to the stated limit.
\end{proof}
Within-building serial dependence is compatible with this result. The i.i.d. building-cluster assumption is a statistical idealization, not a consequence of changing integer seeds. The theorem establishes a large-cluster limit; it does not give finite-sample unbiasedness of the ratio. For fixed $H$, one additional truncated cluster does not change the probability limit if its absolute numerator and denominator totals have uniformly bounded expectations: Markov's inequality makes each such total divided by the number of complete clusters converge to zero in probability.

\end{document}